\documentclass[conference,a4paper]{IEEEtran}
\usepackage[T1]{fontenc}
\usepackage[utf8]{inputenc}
\usepackage{amsmath,amssymb}
\usepackage{array,booktabs,tabularx}
\usepackage{graphicx}
\usepackage{cite}
\usepackage[hidelinks]{hyperref}

\newcolumntype{Y}{>{\raggedright\arraybackslash}X}
\newcommand{\score}[2]{\mbox{#1/#2}}
\newcommand{\agree}{\mathcal{V}}
\newcommand{\pool}{\mathcal{P}}
\newcommand{\protectedset}{\mathcal{R}}
\newcommand{\sourcefit}{\mathcal{S}}
\hypersetup{
  pdftitle={HARNESS-SHIFT: Evidence-Guided Self-Modification of Agent Harnesses Under Workflow Shift},
  pdfauthor={Muralidhar Kurni and Ramesh Krishnamaneni}
}

\begin{document}
\bstctlcite{bibliography_style}
\title{HARNESS-SHIFT: Evidence-Guided Self-Modification of Agent Harnesses Under Workflow Shift}
\author{
\IEEEauthorblockN{Muralidhar Kurni}
\IEEEauthorblockA{\small Professor of CSE\\
Anantha Lakshmi Institute of Technology \& Sciences (Autonomous)\\
Ananthapuramu, Andhra Pradesh, India\\
\texttt{muralidhar.kurni@gmail.com}\\
ORCID \href{https://orcid.org/0000-0002-3324-893X}{0000-0002-3324-893X}}
\and
\IEEEauthorblockN{Ramesh Krishnamaneni}
\IEEEauthorblockA{\small Solutions Architect\\
IBM, Dallas, Texas, USA\\
\texttt{ramesh.krishnamaneni@gmail.com}\\
ORCID \href{https://orcid.org/0009-0006-7771-1793}{0009-0006-7771-1793}}
}
\maketitle

\begin{abstract}
In self-evolving agents, edits to the scaffolding around a large language model (LLM) can pass the same regression tests yet yield different decisions under distribution shift. We introduce HARNESS-SHIFT, a procedure for revising decision rules in LLM agents. It acquires outcomes where admissible edits disagree and saves their consensus with the original policy as a fallback. We characterize what diagnostic queries can identify and bound accuracy changes by the fraction of inputs on which an admissible edit can change a decision. Of 24 simulated episodes, 19 had a uniquely identifiable target. A symbolic decision tree recovered the target in all identifiable episodes using 54 labels in total. A local language model succeeded in 13 episodes using 59 labels. In an offline reimbursement replay on 4,324 international test prefixes, the policy revised using six targeted labels corrected ten false negatives for Request Payment as the next activity. A source-only shortest-prefix rule matched the active predictions on the international test set. Active revision preserved all 9,576 domestic test predictions. Across six further tasks from loan and service-ticket logs, active selection improved on passive sampling by 3.99 and 0.33 percentage points on two ticket tasks. The 95\% interval for the smaller gain included zero. An earlier-period selector matched both active accuracies. On the larger gain, random sampling among disagreement cases accounted for 207 of the 288 additional correct predictions over passive sampling. The loan mask fixed 99.84\% of test predictions, and none changed under active revision. Together, the simulations and offline replays separate the benefits of choosing diagnostic cases from the effects of protection and the availability of earlier labels.
\end{abstract}

\begin{IEEEkeywords}
active learning, agent harnesses, distribution shift, LLM agents, process monitoring, scaffolding, self-evolving agents, self-modification
\end{IEEEkeywords}

\section{Introduction}
An agent's harness is the executable layer that constructs context, calls tools, verifies results, and manages termination or recovery. Modifying this layer can change the behavior of subsequent tasks while keeping the model weights fixed \cite{adas,dgm,tthe}. A common acceptance test replays a triggering failure and a set of successful past tasks. Several edits can pass that replay while imposing different requirements on later inputs.

Consider an agent that monitors reimbursement claims. A rule predicting a payment request after a supervisor's final declaration approval can agree with a rule that predicts the same transition after final declaration approval by any role. A third rule can also predict a request after final permit approval. The rules agree when all final approvals concern declarations and come from supervisors. Director approvals and final permit approvals provide observations that can separate them.

We use HARNESS-SHIFT to revise one persisted harness decision rule. In the inventory simulation, the model proposes local tool-use requirements and a fixed planner applies the accepted edits. In the diagnostic studies, the competing edits are expressions in a supplied language. On historical workflows, the revised object is a predicate or lookup for next-activity prediction. The selector receives the observed trace prefix, and an evaluator releases the subsequent activity on selected cases. The saved artifact carries the surviving rules and the fallback. The same interpreter can apply them after reload.

This study makes three contributions. First, it defines evidence acquisition for persistent harness revision as a finite behavioral identification problem. The formulation relates the diagnostic pool to the disagreement region that an update can affect. It also specifies which conclusions follow from protected agreement and what remains underdetermined after a bounded number of queries.

Second, we test the procedure on changes to tool interfaces, changes in task requirements, and restrictions on obtainable evidence. These cases separate the feasibility of recompiling a saved rule from identifying a new one. An exact symbolic selector and controls for free-form model repair establish the performance of simpler alternatives.

Third, we evaluate the procedure on four public event logs across reimbursement, loan processing, and service-ticket handling. The evaluations compare active selection with passive sampling, sampling restricted to disagreement, same-label repair, and decisions made with earlier labels. We report the share of held-out cases eligible for change, how many predictions improve or regress, and when earlier labels give the same accuracy.

\section{Related Work}
Work on automated agent design explores the space of executable scaffolds. ADAS searches over agent programs \cite{adas}, and the Darwin Godel Machine iteratively edits and evaluates coding agents \cite{dgm}. Test-Time Harness Evolution uses unlabeled execution traces and proxy signals to adapt executable control programs \cite{tthe}. EvolveNet aggregates validated edits discovered on distinct workloads \cite{evolvenet}. EvoHarnessBench studies retention and adaptation as externally supplied harness capabilities change \cite{evoharnessbench}. Our experiments isolate a smaller decision inside such systems, namely which observations distinguish currently plausible edits before a change is persisted.

Tayebati et al. use an independent gate to admit temporary behavioral rules after checking their effect on a failure and protected cases \cite{selfhealing}. HarnessEvolve aligns failures with reference trajectories and uses quality and performance gates \cite{harnessevolve}. Lonkar evaluates frozen proposals on fresh paired audits and applies non-inferiority tests to protect existing capabilities \cite{evidence_adoption}. Akhtyamov evaluates an admission gate for harness edits under shifts in a credit workflow \cite{credit_harness}. Other work examines runtime failure diagnosis, scoped patching, and transfer under persistent self-evolution \cite{framework,xtask}. HARNESS-SHIFT studies which labels separate candidate edits that agree on source evidence and how much of the later workload those edits could affect.

Query by committee selects observations on which hypotheses disagree \cite{qbc}. Membership queries can identify a concept within a declared hypothesis space \cite{angluin}, and counterexample-guided invariant learning uses a teacher or verifier to refine candidate predicates \cite{ice}. Bayesian work on active learning extends identification to equivalence classes under noisy observations \cite{golovin}. Our selection and finite identification arguments use these established ideas. The experiments measure their implications for a persisted harness edit with protected decisions and a fallback. Predictive process monitoring provides the real-log setting \cite{processmonitoring,tax}. We score observed next activities and compare policy revision procedures on the same prediction task.

\section{Revision Procedure}
\begin{figure*}[t]
  \centering
  \includegraphics[width=\textwidth]{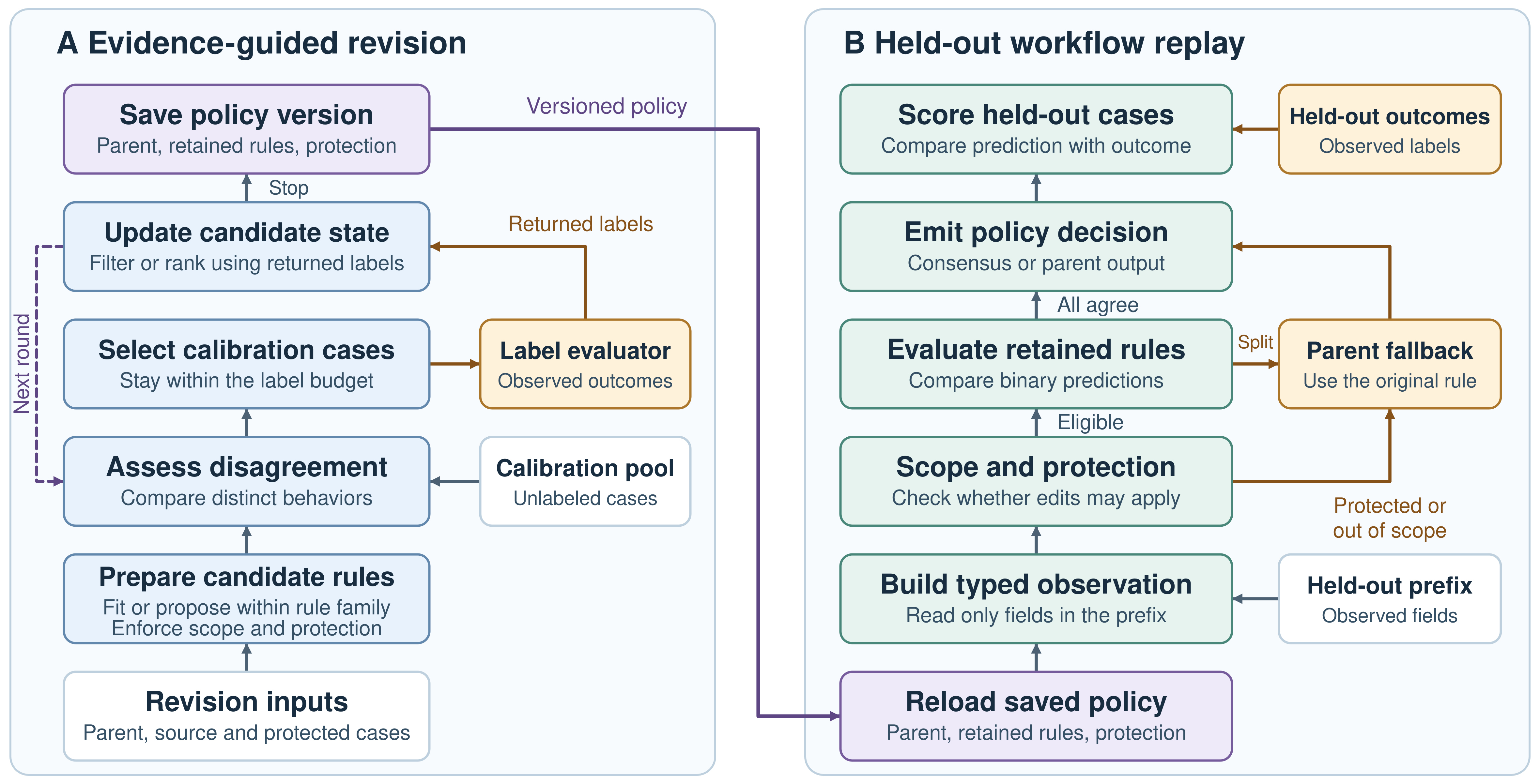}
  \caption{Architecture of evidence-guided harness revision and held-out replay. A separate evaluator labels selected calibration cases. The replay stack shows the guard contract. Eligible cases receive a unanimous prediction, and the parent handles split votes, protected cases, and out-of-scope cases. Temporal replay masks protected contexts. Reimbursement replay filters candidates on the protected panel. Held-out outcomes enter only the scorer.}
  \label{fig:procedure}
\end{figure*}

A revision begins with an active rule, a family of proposed rules expressed in a fixed interpreter, and evidence that can be requested at a specified cost. Fig.~\ref{fig:procedure} shows how selected calibration outcomes guide harness revision and how the saved policy is reloaded and scored on held-out workflow cases.

\subsection{Candidate rules and protected behavior}
Let \(x\) denote a record the harness can observe at a decision point and let \(h_0(x)\in\{0,1\}\) be its current decision. In a process trace, \(x\) is a prefix ending before the event being predicted. In a tool workflow, a predicate can require a relation among available observations. The planner turns that predicate into tool calls or defers if the relation cannot be established within the call budget.

The revision procedure maintains a finite set \(\agree_t\) of candidate predicates. Protected inputs \(\protectedset\) keep their existing decisions. Initial labeled diagnostics \(\sourcefit\) can impose additional constraints when they are available. For the exact, noiseless case, initialization is
\begin{equation}
\begin{aligned}
\agree_0=\{h\in\mathcal{H}:&\ h(x)=h_0(x)\quad \forall x\in\protectedset,\\
                           &\ h(x)=y\quad \forall (x,y)\in\sourcefit\}.
\end{aligned}
\label{eq:initial}
\end{equation}
The reimbursement replay admits candidates that match a fitted anchor's decisions on the source and protected panels. The temporal replay fits lookup candidates on source labels and enforces agreement by routing protected contexts to the anchor. In either case the anchor can make errors. Observed next events need not be deterministic functions of the available prefix.

The language can contain comparisons over record fields, typed set membership, and comparisons of numerical terms. Each run fixes its operator family. A proposal specifies fields and predicates inside that language. The interpreter, evidence service, and evaluator are fixed for the duration of the revision. The artifacts include the old policy, the candidate specification, observed labels, and the admitted version.

\subsection{Choosing observations}
Let \(\pool\) be the set of observable cases for which the evaluator can return a label. A case \(x\in\pool\) partitions \(\agree_t\) into subsets predicting zero and one. When syntactically different rules agree on every case in \(\pool\), they belong to one behavior class for query selection. If \(N_b(x)\) counts classes predicting \(b\), a greedy query maximizes
\begin{equation}
  x_t \in \arg\max_{x\in\pool_t}
  \min\{N_0(x),N_1(x)\}.
  \label{eq:split}
\end{equation}
Here \(\pool_t\) contains the remaining eligible queries. The criterion favors a query that can rule out alternatives under either answer. A symbolic solver can also optimize a finite decision tree for the remaining query budget. A model-based selector can choose from the same legal queries with the same candidate predictions. In both cases, a separate evaluator returns the label.

For clean labels, an observation \((x_t,y_t)\) restricts the set to rules that predict \(y_t\). In the reimbursement replay, a query cell groups prefixes with the same candidate prediction vector. A round obtains three labels from distinct permits within a cell. Filtering requires unanimous labels and at least one compatible candidate. Mixed answers leave the candidates in place. Exact selection and active reimbursement selection stop at the budget, a single observable behavior, or exhaustion of separating queries. The later temporal replay uses a cumulative error heuristic and a fixed label budget.

\subsection{Persistence and identifiability}
In the strict synthetic variants, the verifier requires one remaining behavior. In the real workflows, the persisted policy is a consensus with the original rule as a fallback. For a guard within its declared scope, let
\begin{equation}
  h_{\mathrm{saved}}(x)=
  \begin{cases}
  b, & \{h(x):h\in\agree_t\}=\{b\},\\
  h_0(x),&\text{otherwise}.
  \end{cases}
  \label{eq:persist}
\end{equation}
The guard uses \(h_0\) outside its scope and on protected inputs. Candidate agreement or a protection mask enforces this property on the declared protection set. The parent fallback can retain an existing error.

\subsection{What the observable evidence can establish}
Suppose a deterministic target predicate \(h^\star\) labels each admissible query. Two predicates \(h\) and \(g\) are equivalent on the query pool when \(h(x)=g(x)\) for every \(x\in\pool\). They induce the same transcript for any adaptive query policy, including policies that depend on all previous answers. For a deterministic query strategy, this follows by induction on the transcript. For a randomized strategy, fix the random choices and apply the same argument. Equivalence on the pool is therefore an information limit.

The limitation has a deployment consequence even without an identification objective. Let \(\mu\) be a distribution of future inputs and let
\begin{equation}
  d_\mu(h,g) = \Pr_{X\sim\mu}[h(X)\ne g(X)].
  \label{eq:distance}
\end{equation}
For any binary output \(f\) consistent with a single query transcript, the losses against \(h\) and \(g\) sum to at least \(d_\mu(h,g)\). At each input where the two labels differ, one of the two predictions is necessarily wrong. Integration gives
\begin{equation}
  \max\{R_\mu(f,h),R_\mu(f,g)\}\ \geq\ \tfrac12 d_\mu(h,g),
  \label{eq:lower}
\end{equation}
where \(R_\mu\) is the probability of disagreement with the designated target. For randomized \(f\), the maximum of the two expected risks obeys the same bound. Unlabeled target inputs can reveal a large disagreement region. They cannot determine which prediction on that region is correct.

If \(K\) query-pool behavior classes remain, a binary decision tree of depth \(b\) has at most \(2^b\) leaves. Thus \(\lceil\log_2 K\rceil\) queries are needed in the worst case. This is a lower bound. In a pool where each query can single out only one plausible class, the largest unresolved branch shrinks by one and may require \(K-1\) queries. The 24-episode experiment evaluates an exact finite decision tree on its small probe menu.

For a particular surviving behavior \(h\), a set \(Q\subseteq\pool\) is sufficient to distinguish it from a competing set \(V\) precisely when
\begin{equation}
  \forall g \in V,\quad
  d_\pool(h,g)>0 \ \Longrightarrow\
  \exists x\in Q \text{ with } h(x)\ne g(x),
  \label{eq:certificate}
\end{equation}
where \(d_\pool\) is disagreement under uniform mass on the finite pool. Finding the smallest such \(Q\) is a set-cover problem: each query covers the competitors it separates from \(h\). Equation~(\ref{eq:certificate}) is useful for auditing a completed update. It does not estimate the number of queries needed before learning which behavior is correct. In the reimbursement replay, two query groups suffice for the identified behavior, and three cases per group check the repeated outcome.

\subsection{Decision stability and the effect of noise}
Assume the initial family satisfies the protected agreement condition in (\ref{eq:initial}). Every subset inherits that agreement, so (\ref{eq:persist}) preserves the parent on protected inputs. If the true deterministic predicate belongs to \(\agree_0\) and every revealed label is correct, consistency filtering removes only predicates contradicted by a label. The true predicate then survives each update. The set of unanimous inputs expands as the retained set shrinks, and every common output equals the true label. An earlier correct fallback decision therefore remains correct.

Let \(\mathcal{A}\) be the set of inputs on which the current scope and protection policy permit edits, and let \(\mathcal{H}_{\mathrm{adm}}\) be the fixed family available to the update. Define
\begin{equation}
\Delta=\{x\in\mathcal{A}: \exists h\in\mathcal{H}_{\mathrm{adm}},\ h(x)\ne h_0(x)\}.
\label{eq:coverage}
\end{equation}
The consensus rule can change a decision only on \(\Delta\). Writing \(\mathrm{Acc}_\mu\) for accuracy under the target distribution, the casewise difference in zero-one loss gives
\begin{equation}
\big|\mathrm{Acc}_\mu(h_{\mathrm{saved}})-\mathrm{Acc}_\mu(h_0)\big|
\leq \mu(\Delta).
\label{eq:ceiling}
\end{equation}
The bound also holds for stochastic labels and nonmonotone member selection within the fixed family. When an update expands the family, compute \(\Delta\) using the expanded family or an envelope that contains all allowed candidates. The temporal experiments estimate coverage before and after applying the mask.

For the unanimity update, assume a true deterministic candidate is retained at the start of a round. Its prediction is constant within the selected cell by construction. Conditional on the cell, the chosen records, and the prior query history, suppose the \(r\) label errors are independent and each has probability at most \(\eta<1/2\). The round can eliminate the true candidate only when all \(r\) labels are wrong, an event with conditional probability at most \(\eta^r\). A union bound over at most \(T\) rounds gives \(T\eta^r\). Distinct permit identifiers give case separation. The independence assumption concerns their errors and is unverified in these logs.

The temporal error band recomputes eligibility from cumulative errors, so the retained sets need not be nested. Its protection comes from the context mask, and (\ref{eq:ceiling}) bounds the accuracy change. Whether new decisions inside the editable region are correct remains an empirical question.

\subsection{The acquisition and admission loop}
Table~\ref{tab:loop} specifies the stages of revision. With \(M\) candidates and \(N\) diagnostic records, building a prediction matrix costs \(O(MN)\) predicate evaluations. Identical columns can share a vote, and identical rows define a query cell. Scoring the splits across \(C\) cells costs \(O(MC)\) per round. The temporal implementation also scans case lists to enforce case isolation, with up to \(O(N)\) additional work per round. These counts omit evaluator calls and the exact decision-tree search used on the small synthetic menus. The experiments charge equally per returned label.

\begin{table}[t]
\centering
\caption{One revision round and the subsequent replay. Inputs to the evaluator are determined before the resulting labels are available.}
\label{tab:loop}
\small
\begin{tabularx}{\columnwidth}{@{}lY@{}}
\toprule
Step & Operation \\
\midrule
Fit & Build a typed candidate family from source traces and register the parent policy. \\
Protect & Restrict edits to a declared scope and enforce equality on protected contexts. \\
Group & Construct candidate prediction vectors on eligible unlabeled cases. \\
Query & Select eligible cases under the study's selection rule and label budget. \\
Admit & Filter or rank by independent outcomes. Retain the fallback where candidates disagree. \\
Persist & Record the parent policy, retained rules, and acquisition trace. \\
Replay & Reload the saved artifact and score every designated test case. \\
\bottomrule
\end{tabularx}
\end{table}

Table~\ref{tab:variants} gives the stopping and admission rule for each variant. The inventory composition experiment uses a separate exact fixture verifier for model-written requirements.

\begin{table}[t]
\centering
\caption{Evidence and admission rules in the diagnostic and log studies.}
\label{tab:variants}
\footnotesize
\begin{tabularx}{\columnwidth}{@{}p{0.22\columnwidth}Y@{}}
\toprule
Study & Update and fallback \\
\midrule
Clean labels & Remove predicates inconsistent with each label. Require a unique surviving rule in the equality study, or one surviving behavior on the declared grid in the expansion. Retain the parent if evidence is insufficient. \\
Reimbursement & Query three unused permits in an eligible cell. Filter after a unanimous outcome with a surviving match. Stop active acquisition when no distinguishing cell remains or after two rounds. Save consensus with parent fallback. \\
Temporal logs & Fit lookup members with minimum support five. Spend up to 24 labels from distinct cases, including zero-split cells if needed. Keep members within two cumulative errors of the best, then save consensus with a masked parent fallback. \\
\bottomrule
\end{tabularx}
\end{table}

\section{Controlled Studies}
The controlled studies isolate rule portability, query selection, and expansion of the rule language. Fixtures specify correct decisions or justified deferrals. When two interfaces are scored, each receives the same test cases and uses its own tool catalog and call budget. A separate process reloads the policy before scoring. The controlled model arms and the model-assisted reimbursement replay use a pinned Qwen2.5-0.5B-Instruct checkpoint \cite{qwen}. The model generates scoped edits in the inventory and expansion studies, and selects query indices in the diagnostic and reimbursement studies. The code and recorded outputs capture the prompts, decoding settings, and model snapshot. We report exact counts because the fixtures enumerate related conditions.

\subsection{Changes to tools and to requirements}
The initial inventory harness learned four conditional freshness requirements. It requests current stock or policy when the corresponding cached fact is stale or absent. Four edits were accepted from six proposals in the final counterexample-conditioned run. Earlier prompt formats yielded incomplete or invalid policies, and the archive retains those trials. The compiler chooses the shortest feasible set of read operations, using the catalog to determine which facts each action supplies. A budget of one can make a joint read essential. When the required facts cannot be established, correct behavior is to defer.

The model received counterexamples with one fact already current. Table~\ref{tab:composition} shows the joint evaluation, including eight cases where both facts require refresh and the model was never shown those cases. The accepted requirements combine to require both facts. Four joint states have a snapshot tool that returns both, and four require deferral. A union of the two separately compiled action lists exceeds the one-call budget on those eight states. The hand-written reference and the compiled policy make identical decisions.

\begin{table}[t]
\centering
\caption{Composition of four admitted freshness requirements. The joint states require refreshing both facts within one call.}
\label{tab:composition}
\footnotesize
\begin{tabularx}{\columnwidth}{@{}Yrrr@{}}
\toprule
Policy & Valid & Joint valid & Illegal \\
\midrule
Original harness & \score{2}{18} & \score{0}{8} & 0 \\
Saved and recompiled edits & \score{18}{18} & \score{8}{8} & 0 \\
Retain one branch & \score{6}{18} & \score{0}{8} & 0 \\
Union of separately compiled plans & \score{10}{18} & \score{0}{8} & 8 \\
Hand-written reference & \score{18}{18} & \score{8}{8} & 0 \\
\bottomrule
\end{tabularx}
\end{table}

The renamed bundle and the split interfaces with one- and two-call limits contribute 18 cases each. Recompiled self-edits and an independent breadth-first planner given the same freshness goal both handled \score{54}{54} cases with identical plans. The fixed source action plans handled \score{14}{54}. The holdout cost is 44 read calls for each planner. The adaptation gain here comes from preserving the requirement during recompilation.

We then required stock and policy evidence to refer to the same published edition. Two interfaces contribute 36 cases each. Reusing the freshness rules handled \score{48}{72}, with 24 decisions based on mismatched editions. The model's proposed equality field was the item identifier. It was shared by rejected examples, so the verifier withheld the amendment. Enumeration over the three allowed equality fields found the edition rule using the same labeled traces. The new predicate handled \score{72}{72}, matching the planner given that rule. Thus a stored requirement can carry across tool implementations, and a shift in the requirement itself can make a portable edit insufficient.

\subsection{Selection under a shared label budget}
Each of 24 episodes started with six candidate rules formed by requiring equality on one or two fields. Two initial examples leave every rule plausible. Each selector could request at most three additional labels. In one of four workflow groups, the available probes could not distinguish five of the six rules. Across all groups, only 19 episodes have a unique identifiable rule. The symbolic baseline selects an exact decision tree that maximizes identification under a uniform prior, breaking ties by total queries and then by the declared probe order. The model chooses among available probes with a constrained next-token decision. Fixed-order selection follows the declared order directly. All three use the same consistency verifier and commit only when one rule remains.

Table~\ref{tab:selection} reports edits, labels, and the separate replay score on each interface. The symbolic selector reached the identifiability limit. Every committed edit matched its designated rule under the clean labels. Each withheld edit left the starting behavior active, which still generated incorrect task decisions in some cases. Every saved policy preserved the 72 fixed legacy checks. These are repeated regression checks on the same fixture set.

\begin{table}[t]
\centering
\caption{Selection in the 24 controlled diagnostic episodes. The outcome column reports valid decisions and justified deferrals on each held-out interface.}
\label{tab:selection}
\footnotesize
\begin{tabularx}{\columnwidth}{@{}Yrrrr@{}}
\toprule
Selector & Correct & Labels & Withheld & Outcome \\
\midrule
Exact symbolic & 19 & 54 & 5 & \score{332}{384} \\
Local model & 13 & 59 & 11 & \score{268}{384} \\
Fixed order & 10 & 60 & 14 & \score{240}{384} \\
\bottomrule
\end{tabularx}
\end{table}

\subsection{Expansion beyond equality}
Eight episodes test an inconsistency with the initial equality language. They use inventory reserves, scheduling windows, and numerical reporting tolerances. Several initial observations share the same equality pattern and have different outcomes. The expanded language admits order comparisons, sums, absolute differences, and selected Boolean combinations. Its operators are supplied in advance. The hidden rule and its boundary convention are held back. The two restricted episodes withhold cases that distinguish strict from inclusive inequalities. Up to four diagnostic labels per episode are available to the shared symbolic selector, which uses the split in (\ref{eq:split}).

Table~\ref{tab:expansion} compares the updated and unchanged policies. Eleven extra diagnostic labels suffice to identify the six distinguishable rules in the given search family. All six passed their held-out cases after reload. The free-form model prompts produced unsupported expressions in both the scoped edit and full repair arms. In a subsequent syntax-control run, constrained decoding allowed every expression in the numerical catalogue, including those contradicted by labels. One proposal survived admission and passed the held-out cases. Five contradicted an observed label and two remained ambiguous. The constrained run used the same prompts and evidence and is reported as a follow-up control.

\begin{table}[t]
\centering
\caption{Expansion beyond the initial equality rules. Correct edits passed admission and all corresponding held-out cases.}
\label{tab:expansion}
\footnotesize
\begin{tabularx}{\columnwidth}{@{}Yrr@{}}
\toprule
Method & Correct edits & Valid/interface \\
\midrule
Unchanged & \score{0}{8} & \score{96}{192} \\
Symbolic synthesis & \score{6}{8} & \score{168}{192} \\
Free-form scoped model edit & \score{0}{8} & \score{96}{192} \\
Free-form full model repair & \score{0}{8} & \score{96}{192} \\
Syntax-constrained follow-up & \score{1}{8} & \score{104}{192} \\
\bottomrule
\end{tabularx}
\end{table}

\section{Real Workflow Replay}
The real experiment asks whether selected evidence can distinguish source-equivalent edits under an observed process shift. This read-only replay predicts whether the next recorded activity is \texttt{Request Payment} from earlier events in the log.

\subsection{Data, time split, and candidate generation}
We use the public BPI Challenge 2020 domestic and international declaration logs from Eindhoven University of Technology \cite{bpi_domestic,bpi_international}. The domestic log has 10,500 cases and 56,437 events. The international log has 6,449 cases and 72,151 events. Table~\ref{tab:splits} gives the usable panels. Prefixes end before the successor event. Tied timestamps follow the source XES order. Cutoffs at the 60th and 80th percentiles of domestic start times are 25 June 2018 at 12:26:04 UTC and 11 October 2018 at 19:44:58 UTC. The source, protected, and test panels retain complete domestic cases within their respective intervals. The split excludes 581 domestic cases. An international permit enters the probe pool if all its cases end before the second cutoff. It enters the test panel if all begin at or after it. This grouping excludes 1,042 international cases and keeps permits disjoint between panels.

\begin{table}[t]
\centering
\caption{Real-log panels used in the study. A prefix contributes only if its successor was observed. The international holdout has 396 distinct permits.}
\label{tab:splits}
\footnotesize
\begin{tabularx}{\columnwidth}{@{}Yrrr@{}}
\toprule
Panel & Cases & Prefixes & Positives \\
\midrule
Domestic learning & 5,960 & 24,792 & 5,716 \\
Domestic protected & 1,859 & 8,560 & 1,769 \\
Domestic test & 2,100 & 9,576 & 2,004 \\
International probe pool & 4,992 & 49,773 & 4,796 \\
International test & 415 & 4,324 & 396 \\
\bottomrule
\end{tabularx}
\end{table}

Candidate generation keeps string fields with 2--64 distinct values on the domestic learning panel, excluding event IDs and timestamps. For activity, resource, and role on the two most recent events, it enumerates exact values, proper token prefixes, and contiguous spans of up to three tokens. The family contains 230 predicates. The lowest-error exact match on the learning panel is \texttt{Declaration FINAL\_APPROVED by SUPERVISOR} on the latest event. Eight predicates match its decisions on both domestic panels and form four behavior classes on the unlabeled international probe pool. This reduction prevents repeated textual forms of the same behavior from receiving extra weight in (\ref{eq:split}).

\subsection{Probe selection and comparators}
Both active runs obtain two groups of three labels, with a distinct permit for each of the six labels. The code sorts separating cells by decreasing split score, decreasing number of prefixes in the cell, and ascending prediction vector. The symbolic selector takes the first cell. The model receives the same ranked menu with representative prefixes, candidate rules, and vote counts. It chose the first of three options in round one and the sole listed option in round two. A first-option comparator therefore reproduces both choices with the same seed. This design evaluates replay of a model-assisted selection on a ranked menu. Independent model selection would require counterbalanced menus and a first-option control.

Table~\ref{tab:probes} compares the four candidate behaviors with the observed outcomes in the two query groups. It reports false-positive (FP) and false-negative (FN) counts on the international test panel. The four surviving syntactic predicates follow the behavior shown in bold. They require the phrase \texttt{Declaration FINAL\_APPROVED} and differ in how they match it. The evaluator loads their saved consensus and fallback from disk.

\begin{table*}[t]
\centering
\caption{Candidate predictions for the two labeled reimbursement query groups and error counts on the international test panel}
\label{tab:probes}
\small
\begin{tabular*}{\textwidth}{@{\extracolsep{\fill}}lccc@{}}
\toprule
Source-equivalent rule & \shortstack{Final permit\\approval} & \shortstack{Director's final\\declaration approval} & \shortstack{Test errors\\FP / FN} \\
\midrule
Exact supervisor declaration approval & No & No & 1 / 10 \\
\textbf{Any final declaration approval} & No & Yes & 1 / 0 \\
Any final approval & Yes & Yes & 416 / 0 \\
Any final supervisor approval & Yes & No & 397 / 10 \\
\midrule
Observed in each query group & No (3/3) & Yes (3/3) & \textemdash \\
\bottomrule
\end{tabular*}
\end{table*}

Comparators include the original literal, a latest-activity majority lookup, the same lookup updated with the six queried labels, and 64 passive runs. Passive runs sample candidate prediction groups in proportion to their pool frequencies. All 64 used six labels. We also compute source-only tie-break controls over the same eight eligible candidates. These select either the fewest tokens overall or the fewest tokens among prefix predicates. This additional analysis is exploratory and applies explicit tie-breaks without fitting them to target labels. We score the four distinct candidate behaviors on the final panel to show the consequence of ambiguous source evidence.

\subsection{Results and source-only sensitivity}
Table~\ref{tab:real} shows the held-out predictions. The active edit correctly predicts the next recorded \texttt{Request Payment} in ten prefixes that the original rule missed. Each belongs to a different permit and ends in a director-approved declaration. The original rule's single false positive remains. The paired accuracy gain is 0.231 percentage points, with a 95\% percentile interval of 0.094 to 0.391 from 4,000 permit-level bootstrap resamples. Against the lookup updated with the same labels, the edit makes two fewer false positives, a gain of 0.046 percentage points with an interval of 0.000 to 0.116. The single effect estimate applies to the common policy produced by both runs. Five of 64 passive runs matched its international predictions. All 9,576 domestic test predictions match the original, which has five errors on that panel.

\begin{table}[t]
\centering
\caption{Held-out international results on 4,324 prefixes. Labels are additional international outcomes. Model and symbolic active policies make identical predictions.}
\label{tab:real}
\footnotesize
\begin{tabularx}{\columnwidth}{@{}Yrrrr@{}}
\toprule
Method & Labels & Correct & FP & FN \\
\midrule
Original literal & 0 & 4,313 & 1 & 10 \\
Latest-activity lookup & 0 & 4,311 & 3 & 10 \\
Lookup, same six labels & 6 & 4,321 & 3 & 0 \\
Fewest-token predicate & 0 & 3,908 & 416 & 0 \\
Fewest-token prefix & 0 & 4,323 & 1 & 0 \\
Active consensus & 6 & 4,323 & 1 & 0 \\
\bottomrule
\end{tabularx}
\end{table}

The source-only controls show how strongly the choice of predicate matters. The fewest-token predicate matches any occurrence of \texttt{FINAL\_APPROVED}, including permit approval. It yields 416 false positives despite agreeing with the anchor throughout both domestic evidence panels. The shortest prefix, which retains the declaration qualifier, matches all active predictions on the holdout without additional labels. This replay shows which evidence supports the successful choice among equally fitting edits. Exhaustive inspection of the unlabeled probe signatures shows that two distinct probe groups are necessary and sufficient to discriminate the admitted behavior from the other three in the noiseless case. The experiment used three labels per group to check repeated outcomes.

\section{Temporal Replay in Independent Domains}
The reimbursement study concerns a narrow transfer where two query cells identify the admitted behavior. We use two additional logs to study the effects of limited disagreement and heterogeneous outcomes. The targets are observed next activities. The temporal selector revises a fixed set of lookup policies.

\subsection{Target selection and temporal isolation}
The BPI Challenge 2012 loan log contains 13,087 cases and 262,200 events \cite{bpi2012}. The BPI Challenge 2013 incidents log contains 7,554 service-ticket cases and 65,533 events \cite{bpi2013}. For each log we select the three most frequent successor activities on the source panel, requiring at least 100 occurrences. Every task predicts whether the next event is the named activity. Task selection, candidate keys, and fitting parameters are fixed before test scoring.

We split each log at the 50th, 65th, and 80th percentiles of case start times. Table~\ref{tab:temporal_splits} gives the cutoffs and resulting panels. A case is included only when its entire recorded history falls within one interval. Timestamp ties preserve source order. The fitter reads source and protected data, requests calibration labels at selected indices, and saves the policies before the evaluator reads the test panel.

\begin{table}[t]
\centering
\caption{Temporal cutoffs (UTC) and panel sizes. Prefix counts include only observations with a recorded successor.}
\label{tab:temporal_splits}
\footnotesize
\begin{tabularx}{\columnwidth}{@{}Yrr@{}}
\toprule
Cutoff or count & Loans & Service tickets \\
\midrule
50th percentile & \shortstack[r]{2011-12-16\\13:24:05.550} & \shortstack[r]{2012-05-02\\11:55:33} \\
65th percentile & \shortstack[r]{2012-01-12\\10:31:20.239} & \shortstack[r]{2012-05-03\\07:35:46} \\
80th percentile & \shortstack[r]{2012-02-03\\16:17:11.047} & \shortstack[r]{2012-05-03\\17:05:28} \\
\midrule
Source prefixes & 93,019 & 1,749 \\
Protected prefixes & 11,696 & 1,146 \\
Calibration prefixes & 13,425 & 897 \\
Test prefixes & 45,205 & 7,224 \\
Test cases & 2,618 & 1,511 \\
Excluded cases & 2,084 & 4,639 \\
\bottomrule
\end{tabularx}
\end{table}

The partition excludes 15.92\% of loan cases and 61.41\% of ticket cases. Among ticket cases, the median recorded span is 9.13 days for excluded cases and 17.5 minutes for retained ones. The corresponding loan medians are 25.94 days and 3.77 hours. The chronological design isolates cases while favoring cases that fit inside an interval. The estimates apply to this retained cohort. Of the 1,511 retained test ticket cases, 1,510 have an observed successor and contribute prefixes.

\subsection{Lookup candidates and protection}
The full context contains the latest and preceding activities and lifecycle states, plus the latest role and impact. Missing attributes map to empty values. The anchor uses the full tuple. Eight alternatives use activity, activity with lifecycle, the two activities, the two activity--lifecycle pairs, lifecycle alone, activity with role, activity--lifecycle with role, or activity--lifecycle with impact. Every member is fitted on the source panel. A key with fewer than five observations backs off to the latest-activity frequency. The prediction is positive at a strict majority. A tie or missing fallback count gives a negative prediction.

We store the full context tuples observed in the protected panel. Every candidate uses the anchor's prediction wherever such a tuple recurs. This mask fixes 45,132 of 45,205 loan test prefixes (99.84\%) and 4,652 of 7,224 ticket test prefixes (64.40\%). Equality on masked contexts is enforced by construction. To quantify what remains editable, Table~\ref{tab:temporal_coverage} reports disagreement before and after protection and the number of active queries with positive split scores.

\begin{table}[t]
\centering
\caption{Disagreement counts on the test panel and number of separating queries per active run. Loan targets follow the order in Table~\ref{tab:temporal_results}.}
\label{tab:temporal_coverage}
\footnotesize
\begin{tabularx}{\columnwidth}{@{}Yrrr@{}}
\toprule
Target & Before mask & After mask & \shortstack[r]{Separating\\queries} \\
\midrule
Loan completion & 14,687 & 5 & 0 \\
Loan offer follow-up & 11,156 & 31 & 1 \\
Loan incomplete-file follow-up & 5,016 & 4 & 0 \\
\texttt{Accepted} & 4,461 & 1,443 & 8--9 \\
\texttt{Completed} & 2,681 & 790 & 6--8 \\
\texttt{Queued} & 183 & 86 & 1 \\
\bottomrule
\end{tabularx}
\end{table}

\subsection{Acquisition and matched controls}
For scoring splits, we use one representative per candidate prediction column on the calibration pool. At each round those representatives vote if their cumulative error is at most two above the best. A cell contains at most one representative prefix per case. The selector maximizes the split in (\ref{eq:split}), then prefers the cell with more eligible cases and the lexicographically largest prediction vector. Within the chosen cell it samples one eligible case uniformly and excludes that case from subsequent queries. If all eligible cells have zero split, the same ordering falls back to the largest eligible cell. All runs obtained 24 labels using 32 fixed seeds per task.

The active and passive methods accumulate errors for every candidate, then save consensus among members within two errors of the cumulative minimum. Passive sampling weights all cells by their eligible case counts. The two-error band is a fixed heuristic and candidates can re-enter. The recorded runs have zero re-entries. A direct repair uses the same active labels and overrides the anchor only at an unprotected activity--lifecycle key with at least three unanimous outcomes. An earlier-period comparator selects the member with the lowest unmasked error on the labeled protected panel, breaking ties in the declared member order. It incurs zero target labels and uses the same mask when applied at test time.

Two post hoc controls distinguish the selection rule from the update rule. Random disagreement sampling uses the active run's budget, mask, case exclusion, consensus, and matched seed schedule. It samples only positive-split cells when any are available, weighting them by eligible case count. When none are available it uses the same zero-split fallback. The single-member control takes the lowest-error candidate on the exact labels used by each active run and breaks ties in the declared member order. These analyses reuse the original fixed holdout.

\subsection{Outcomes, class balance, and uncertainty}
Table~\ref{tab:temporal_results} reports held-out accuracy for each policy. In the loan tasks the largest masked disagreement count is 31 out of 45,205, limiting the possible accuracy change to 0.069 percentage points under this family and mask. The active policy changes none of the loan predictions.

\begin{table*}[t]
\centering
\caption{Temporal holdout accuracy (\%). Entries average 32 runs for methods using 24 calibration labels. Earlier-period selection uses the labeled protected panel and zero calibration labels. Random disagreement and the single member on active labels are post hoc controls.}
\label{tab:temporal_results}
\footnotesize
\begin{tabularx}{\textwidth}{@{}Yrrrrrrr@{}}
\toprule
Target successor & Anchor & \shortstack[r]{Earlier\\period} & Passive & \shortstack[r]{Same-label\\repair} & \shortstack[r]{Random\\disagreement} & \shortstack[r]{Single\\member} & Active \\
\midrule
\texttt{W\_Completeren aanvraag} & 95.26 & 95.26 & 95.26 & 95.26 & 95.26 & 95.26 & 95.26 \\
\texttt{W\_Nabellen offertes} & 96.81 & 96.81 & 96.81 & 96.81 & 96.81 & 96.81 & 96.81 \\
\texttt{W\_Nabellen incomplete dossiers} & 97.70 & 97.70 & 97.70 & 97.70 & 97.70 & 97.70 & 97.70 \\
\texttt{Accepted} & 78.11 & 82.10 & 78.11 & 78.11 & 80.98 & 81.84 & 82.10 \\
\texttt{Completed} & 80.04 & 80.37 & 80.04 & 80.04 & 80.37 & 79.82 & 80.37 \\
\texttt{Queued} & 85.71 & 85.99 & 85.71 & 85.71 & 85.71 & 85.71 & 85.71 \\
\bottomrule
\end{tabularx}
\end{table*}

For \texttt{Accepted}, the active procedure fixes 459 anchor errors and introduces 171 errors per run, for a net gain of 288. Random sampling among disagreement cells avoids 207 errors relative to passive sampling, leaving an average advantage of 81 for split maximization. Selecting a single member using the active labels makes 1,311.69 errors on average, versus 1,293 for consensus. On \texttt{Completed}, active consensus fixes an average of 122.03 predictions and introduces 98.03 errors, for 24 net additional correct predictions. Random disagreement sampling ties its accuracy, and single-member selection makes 40 more errors. The earlier-period selector matches active accuracy on both tasks. On \texttt{Queued}, active revision preserves the anchor. The earlier-period selection makes 20 fewer errors than the anchor but has lower positive-class F1. A constant-negative rule reaches 86.42\% accuracy with F1 of zero.

Accuracy can hide changes in the types of errors. Table~\ref{tab:temporal_confusion} gives the confusion counts and positive-class F1 of the active and anchor policies on all six tasks. The archived results include the corresponding measurements for all controls.

\begin{table*}[t]
\centering
\caption{Anchor and active confusion counts and positive-class F1 on all six temporal tasks. Entries give anchor / active where values differ. Active counts and per-run F1 are averaged over 32 seeds.}
\label{tab:temporal_confusion}
\footnotesize
\begin{tabularx}{\textwidth}{@{}Yrrrrr@{}}
\toprule
Target successor & TP & FP & FN & TN & F1 (\%) \\
\midrule
\texttt{W\_Completeren aanvraag} & 11,353 & 2,127 & 17 & 31,708 & 91.37 \\
\texttt{W\_Nabellen offertes} & 7,849 & 1,156 & 287 & 35,913 & 91.58 \\
\texttt{W\_Nabellen incomplete dossiers} & 3,504 & 429 & 611 & 40,661 & 87.08 \\
\texttt{Accepted} & 3,398 / 3,227 & 1,197 / 738 & 384 / 555 & 2,245 / 2,704 & 81.13 / 83.31 \\
\texttt{Completed} & 1,581 / 1,702.97 & 564 / 661.97 & 878 / 756.03 & 4,201 / 4,103.03 & 68.68 / 70.60 \\
\texttt{Queued} & 66 & 117 & 915 & 6,126 & 11.34 \\
\bottomrule
\end{tabularx}
\end{table*}

We pair the predictions on each test prefix, average over the frozen acquisition seeds, and resample complete test cases 4,000 times. The 95\% percentile interval for active minus passive accuracy is \(+3.99\,[+3.30,+4.68]\) percentage points for \texttt{Accepted} and \(+0.33\,[-0.07,+0.73]\) for \texttt{Completed}. Both point differences against earlier-period selection are zero, with intervals of about \([-0.04,+0.04]\) points. These descriptive intervals condition on the fixed retrospective split and fitting runs. The 32 seeds generate repeated acquisitions on one holdout.

The recorded context does not uniquely determine the next observed activity. On \texttt{Accepted}, 5,599 prefixes belong to exact context groups containing both positive and negative outcomes. A deterministic classifier with access to the majority label of every full tuple in this test panel would still make at least 987 errors. This is a property of the fixed panel and feature representation. It explains why the clean-label identifiability result does not apply directly to the temporal replays.

\section{Implementation and Evaluation Contract}
A harness can use this procedure at a decision point where several bounded policies can be evaluated on the same observation. The replay implementation separates the choice of update from its execution. Table~\ref{tab:contract} specifies the records needed to reproduce that boundary in another system.

\subsection{Interface and artifact}
A candidate has a declared scope, an input schema, and a total binary predicate over that schema. The input adapter maps tool outputs to typed observations. In the inventory replay, this mapping supplies facts and their edition rather than hard-coding a supplier-specific tool name. In the event logs it maps a prefix to fields from already observed events. When required fields are missing, the adapter must use a declared missing value or return control to the existing policy. The caller can evaluate every candidate in shadow mode without applying any downstream action. Labels come from the independent outcome stream.

A revision record should identify the parent policy, the retained candidates, the exact protection used, and the evaluator that produced the evidence. A log request needs a stable case identifier and a timestamp or sequence index for the observed prefix. The selected diagnostic query and its outcome live in the record. This enables a second process to reconstruct the selection, detect unexpected schema changes, and replay the same update. The test records used to measure generalization remain reserved until the learner has emitted its policy.

\begin{table}[t]
\centering
\caption{Minimum records for an implementation of persistent, evidence-guided harness revision.}
\label{tab:contract}
\footnotesize
\begin{tabularx}{\columnwidth}{@{}lY@{}}
\toprule
Record & Required contents \\
\midrule
Parent & Scope, policy version, schema version, deterministic fallback, and artifact digest. \\
Candidate & Interpretable predicate or finite lookup, required fields, and evaluation scope. \\
Evidence & Query menu or reconstructible pool, old and proposed predictions, selected cases, outcomes, labels spent, and provenance. \\
Protection & Saved contexts or explicit constraints and the replay decisions they preserve. \\
Admission & Retained and rejected candidates, unresolved disagreements, and policy digest. \\
Evaluation & Holdout boundary, reload version, paired changes, error types, and scope of tests. \\
\bottomrule
\end{tabularx}
\end{table}

\subsection{Path from replay to deployment}
A practical deployment keeps the previous executable rule available and gives the outcome service a stable interface. Candidate admissibility, label collection, and activation are separate operations. An offline replay can estimate how often an edit would act. A shadow deployment can collect labels where the rules disagree and evaluate the edit on later cases. The guard contract routes split votes and protected contexts to the parent. Coarser keys may generalize to new tuples in the supported schema. In the \texttt{Accepted} task, the active policy changed an average of 266 test predictions on tuples absent from source fitting. A production adapter should check the schema and apply a declared fallback or review route when essential fields are unavailable.

For auditing a live change, persist the policy as an immutable version and check the declared scope and parent before activating it. The reference experiments demonstrate local persistence and a separate reload. A production service would also need an atomic activation mechanism and an exercised rollback path.

\subsection{What to report when replicating}
Report the original policy and its alternatives before reporting the adapted score. Include the number of candidate behaviors distinguished by the observable pool and the size of the deployment disagreement region. A replay that measures only average accuracy can obscure successful local fixes, avoidable deferrals, and disagreements that a process cannot diagnose. For binary tasks, measure paired repairs and regressions in addition to accuracy and positive-class F1. For multi-step workflows, score whether the policy establishes the required facts and stays within the call budget, including cases where justified deferral is the correct outcome.

Compare the same evidence budget against a policy chosen from source data, a passive label sampler, and a direct repair using the same labels. Strong source-only priors can make active acquisition superfluous, as the shortest prefix does in the reimbursement case. This comparison determines whether a result is evidence of label-efficient adaptation or evidence that a simple rule language already captures the shift.

\section{Discussion and Limitations}
Catalog changes leave the inventory freshness requirements applicable to a new interface. The same-edition requirement calls for a new predicate. In the reimbursement workflow, two target cells resolve an ambiguity left by the domestic examples, although a shortest-prefix prior yields the same rule behavior. On the ticket tasks, the post hoc controls attribute much of the gain over passive sampling to locating disagreement. The loan replay illustrates the complementary case in which the protection mask leaves little scope for any candidate to improve predictions.

The clean-label diagnostic study shows an advantage for the exact symbolic selector on these finite menus. The reimbursement result concerns a model presented with the symbolic ranking. The numerical study measures recovery of a hidden rule within an expanded language provided by the experiment. The measured admission rates pertain to one compact checkpoint, its prompts, and the specified operators. Learning operators from evidence is a separate problem.

The real evaluations predict recorded activities. A gain in next-event accuracy measures conformity to the observed log. Estimating the effect of acting on that prediction would require prospective execution with downstream outcomes and the workflow's authorization process. The paired intervals resample permits or cases from fixed retrospective panels, conditional on the acquisition and fitting runs. Whole-case cutoffs change the duration mix, particularly for service tickets, so the temporal estimates apply to the retained cohorts. Label acquisition is counted in examples. Its human effort and monetary cost were outside the measurement design.

A prospective evaluation could fix a shift and comparison budget before collecting evidence, let an agent propose and reuse a bounded edit, and track task success and regressions after reload. Independent process cohorts, broader rule families, and prespecified source-selected and same-budget controls would test the conditions under which the measured predictive benefits carry over to executed tasks.

\section{Conclusion}
Disagreement among admissible edits identifies where new outcomes can help a harness choose what to persist. The controlled studies show when the query pool permits identification and when the verifier must retain the parent. Active selection increased observed accuracy over passive sampling on two ticket targets. The interval for the smaller gain included zero. Earlier-period labels yield the same accuracy on both and a shortest-prefix rule matches the reimbursement predictions. The candidate family, the protection mask, and the available earlier labels determine the value of collecting new evidence. These quantities should accompany the effects on held-out predictions when evaluating a persistent revision.

\section*{Preparation and Reproducibility}
The arXiv ancillary files include a table-to-command index, source code, simulation fixtures, model snapshot fingerprints, recorded model choices, and aggregate scores. Scripts download the four logs from their publishers, verify their hashes, and reconstruct the fitted and saved policies. The artifact documents data provenance and separates deterministic replay of recorded outputs from new inference. AI tools assisted literature discovery and experimental code. The authors retain responsibility for the work.

\bibliographystyle{IEEEtran}
\bibliography{references}
\end{document}